%% file: main.tex
\documentclass[10pt,twocolumn,letterpaper]{article}
\usepackage[pagenumbers]{cvpr}
\input{preamble}
\usepackage{stfloats}

\definecolor{cvprblue}{rgb}{0.21,0.49,0.74}
\usepackage[pagebackref,breaklinks,colorlinks,allcolors=cvprblue]{hyperref}

\def\confName{CVPR}
\def\confYear{2027}
\title{\OURS: Contact-Grounded Human-Scene Interaction Synthesis\\with Agent Guidance}
\author{Xinyi Zhang$^{1}$\qquad Lei Li$^{2}$\qquad Angela Dai$^{1}$\\[4pt]
$^{1}$Technical University of Munich\qquad $^{2}$University of Virginia\\[4pt]
{\small\url{https://xzhang-t.github.io/CoAct/}}}
\begin{document}
\maketitle
\input{figures/teaser}
\input{sections/00_abstract}

\input{sections/01_introduction}

\input{figures/overview}
\input{sections/02_related_work}
\input{sections/03_method}

\input{sections/04_experiments}

\input{sections/05_conclusion}

\section*{Acknowledgements}
The research presented is supported by the TUM Georg Nemetschek Institute Artificial Intelligence for the Built World and the ERC Starting Grant SpatialSem (101076253). L.~Li acknowledges the UVA Comprehensive Cancer Center Accelerating Innovation Fund.
{\small
\bibliographystyle{ieeenat_fullname}
\bibliography{references}
}
\clearpage
\appendix
\setcounter{figure}{0}\setcounter{table}{0}\setcounter{equation}{0}
\renewcommand{\thefigure}{S\arabic{figure}}
\renewcommand{\thetable}{S\arabic{table}}
\renewcommand{\theequation}{S\arabic{equation}}
\twocolumn[{\centering\Large\bf Supplementary Material\par\vspace{1.5em}}]
\input{sections/07_supplementary}
\end{document}

%% file: preamble.tex
\usepackage{graphicx}
\usepackage{microtype}
\usepackage{amsmath,amssymb}
\usepackage{booktabs}
\usepackage{tabularx}
\usepackage{cuted}
\usepackage{caption}
\graphicspath{{figures/}}

\newcommand{\OURS}{CoAct\xspace}
\usepackage{multirow}

\AtBeginDocument{%
  \setlength{\abovedisplayskip}{4pt plus 1pt minus 1pt}%
  \setlength{\belowdisplayskip}{4pt plus 1pt minus 1pt}%
  \setlength{\abovedisplayshortskip}{2pt plus 1pt}%
  \setlength{\belowdisplayshortskip}{4pt plus 1pt minus 1pt}%
  \setlength{\jot}{1pt}%
  \setlength{\textfloatsep}{6pt plus 1pt minus 1pt}%
  \setlength{\dbltextfloatsep}{6pt plus 1pt minus 1pt}%
  \setlength{\floatsep}{6pt plus 1pt minus 1pt}%
  \setlength{\dblfloatsep}{6pt plus 1pt minus 1pt}%
  \setlength{\intextsep}{6pt plus 1pt minus 1pt}%
  \raggedbottom
}
\makeatletter
\renewcommand\paragraph{\@startsection{paragraph}{4}{\z@}%
  {3pt plus 1pt minus 1pt}{-1em}{\normalfont\normalsize\bfseries}}
\makeatother
\makeatletter
\def\cvprsubsection{\@startsection{subsection}{2}{\z@}%
  {-5pt plus -1pt minus -1pt}{3pt}{\elvbf}}
\makeatother

\makeatletter
\newcommand{\compactsection}[1]{%
  \let\savedcompactsection\cvprsection
  \def\cvprsection{\@startsection{section}{1}{\z@}%
    {-6pt plus -1pt minus -1pt}{4pt}{\large\bf}}%
  \section{#1}%
  \let\cvprsection\savedcompactsection
}
\newcommand{\compactparagraph}[1]{%
  \@startsection{paragraph}{4}{\z@}%
    {2pt}{-1em}{\normalfont\normalsize\bfseries}{#1}}
\makeatother

%% file: figures/teaser.tex
\begin{strip}
\centering
\includegraphics[width=\linewidth]{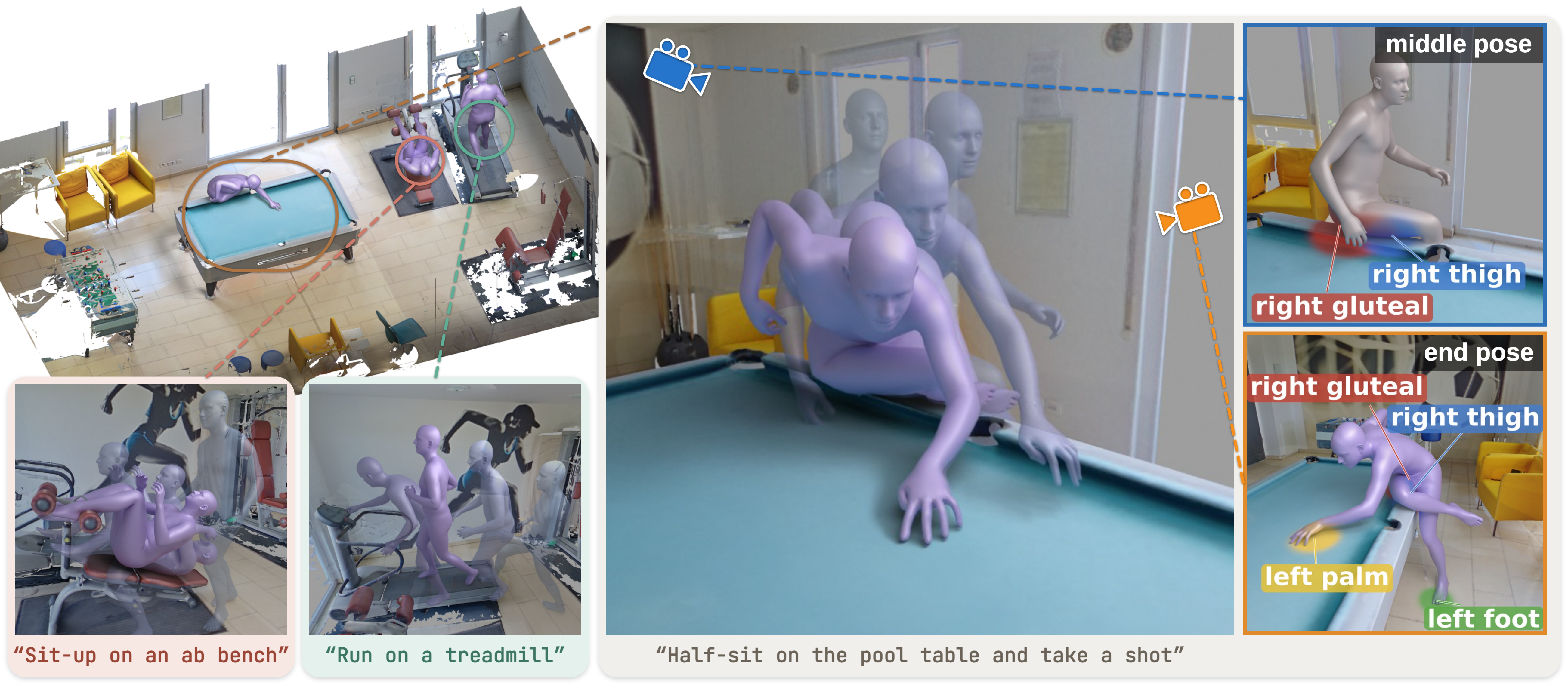}
\captionsetup{hypcap=false}
\captionof{figure}{\textbf{\OURS{} synthesizes 4D human-scene interactions} in an input 3D scene (real scan from ScanNet++\cite{yeshwanth2023scannetpp} shown above) and a text prompt describing the desired interaction. We introduce explicit, revisable  3D contact plans to bridge agent-guided interaction planning with motion refinement. 
To obtain natural motion, we use our optimized 3D motion draft to condition video model synthesis, which can be used to revise the contact plan and produce a final optimized 4D motion.
Our approach does not require any 4D interaction data and can be applied generally to various scene and interaction settings.
}
\label{fig:teaser}
\captionsetup{hypcap=true}
\end{strip}

%% file: sections/00_abstract.tex
\begin{abstract}
Human–scene interaction synthesis involves both higher-level semantic action planning while also coordinating finer-grained body motion within the 3D scene. We present \OURS, an agent-guided approach that couples high-level interaction planning with geometric motion refinement through explicit, revisable 3D contact plans. An agent uses action semantics and scene context to propose initial 3D contact plans, which translate interaction strategy into spatio-temporal constraints between relevant body parts and target scene locations. To realize these plans with more realistic motion, we use a video model prior to provide natural motion from which we can revise the contact plan. The revised contact plan then guides the optimization of the human motion, improving geometric consistency with the 3D scene while preserving the generated movements. Experiments across diverse real-world 3D scenes demonstrate that our approach significantly outperforms existing baselines in semantic alignment and motion naturalness, supporting complex, multi-stage interactions beyond predefined action categories. In our user study, CoAct receives over $94\%$ of pairwise preferences across text following, physical plausibility, and overall motion quality.

\end{abstract}

%% file: sections/01_introduction.tex
\section{Introduction}
\label{sec:introduction}

Understanding human interactions with their environments is essential to many applications, such as content creation, immersive simulations, embodied AI, and robotics. 
Such activities require reasoning about how to act in the environment and coordinating body movement over time. Climbing onto a bunk bed, for example, involves deciding hand and foot placements while changing posture and support. 
These decisions involve high-level action understanding and realizing natural, plausible motion within the scene.

Existing methods have approached the challenging task of human-scene interaction (HSI) by  learning from paired scene-motion data \cite{jiang2024scaling,jiang2024autonomous,ye2026remogen}, using LLMs for planning \cite{wu2025hoifhli,xiao2024unified,li2026hoipage}, and drawing from pretrained generative priors \cite{xu2024interdreamer,li2026zerohsi,li2026hoipage}.
Learned HSI methods~\cite{jiang2024scaling,jiang2024autonomous,ye2026remogen} generate motion conditioned on scene geometry and action descriptions, but their ability to represent general, diverse interactions is constrained by the very limited set of recorded interactions with ground-truth 4D capture.
Frontier large language models (LLMs) are increasingly capable of imagining and planning how to perform an interaction~\cite{li2026hoipage,wu2025hoifhli}, and even drafting human motion in 3D~\cite{anthropic2026claudeopus55,openai2026gpt6astra}. However, these drafts often lack realistic, natural motion. In contrast, pretrained motion and video priors can provide a potential source of natural motion to inform human-object or human-scene interaction synthesis \cite{xu2024interdreamer,li2026zerohsi,li2026hoipage}.
These video-based approaches rely on the generative video prior to determine how the interaction unfolds. As coordinating both interaction and natural motion without additional motion or contact guidance is challenging, the resulting generations may not consistently realize the intended interactions.

We present \OURS, an agent-guided approach that couples high-level interaction planning with geometric motion refinement through explicit, revisable 3D contact plans.
Our key observation is that a high-level interaction strategy can be expressed through rich 3D contact plans specifying where, how, and when the body interacts with the scene. 
These 3D contact plans provide concrete geometric targets and interaction requirements for drafting and refining motion.

Concretely, given a 3D scene and a text prompt of the desired action, a planning agent first proposes an initial 3D contact plan.
The plan organizes the interaction into temporal contact phases, associating body parts with scene targets and specifying how their contacts evolve throughout the action.
These key 3D contacts then allow an author agent to draft an initial coarse motion, 
whose representative keyframes are refined through agent-directed optimization under contact, collision, and pose-prior constraints. 
However, as this motion may be physically plausible but unnatural, we then use the resulting keyframes to guide video synthesis of the interaction.
The resulting video motion offers a much more natural realization of the drafted motion, which we use to revise the initial contact plans for a final spatial optimization of the motion. 

Experiments on real-world scenes from ScanNet++ 
show that \OURS outperforms state-of-the-art HSI methods in interaction realism and motion naturalness. Our agentic approach generalizes across diverse environments and supports complex actions with changing body support and natural motion.

\noindent
In sum, our contributions are as follows:
\begin{itemize}
\item We introduce an agent-guided approach for human-scene interaction motion synthesis, coupling high-level interaction strategy with finer-grained motion realization. 
\item We bridge the interaction strategy and motion realization through explicit, revisable 3D contact plans that specify where, how, and when the body interacts with the scene across contact phases.
This representation guides motion drafting and refinement, with video-informed revisions enabling robust synthesis of diverse interactions.
\end{itemize}

%% file: figures/overview.tex
\begin{figure*}[t]
    \centering
    \includegraphics[width=0.95\textwidth]{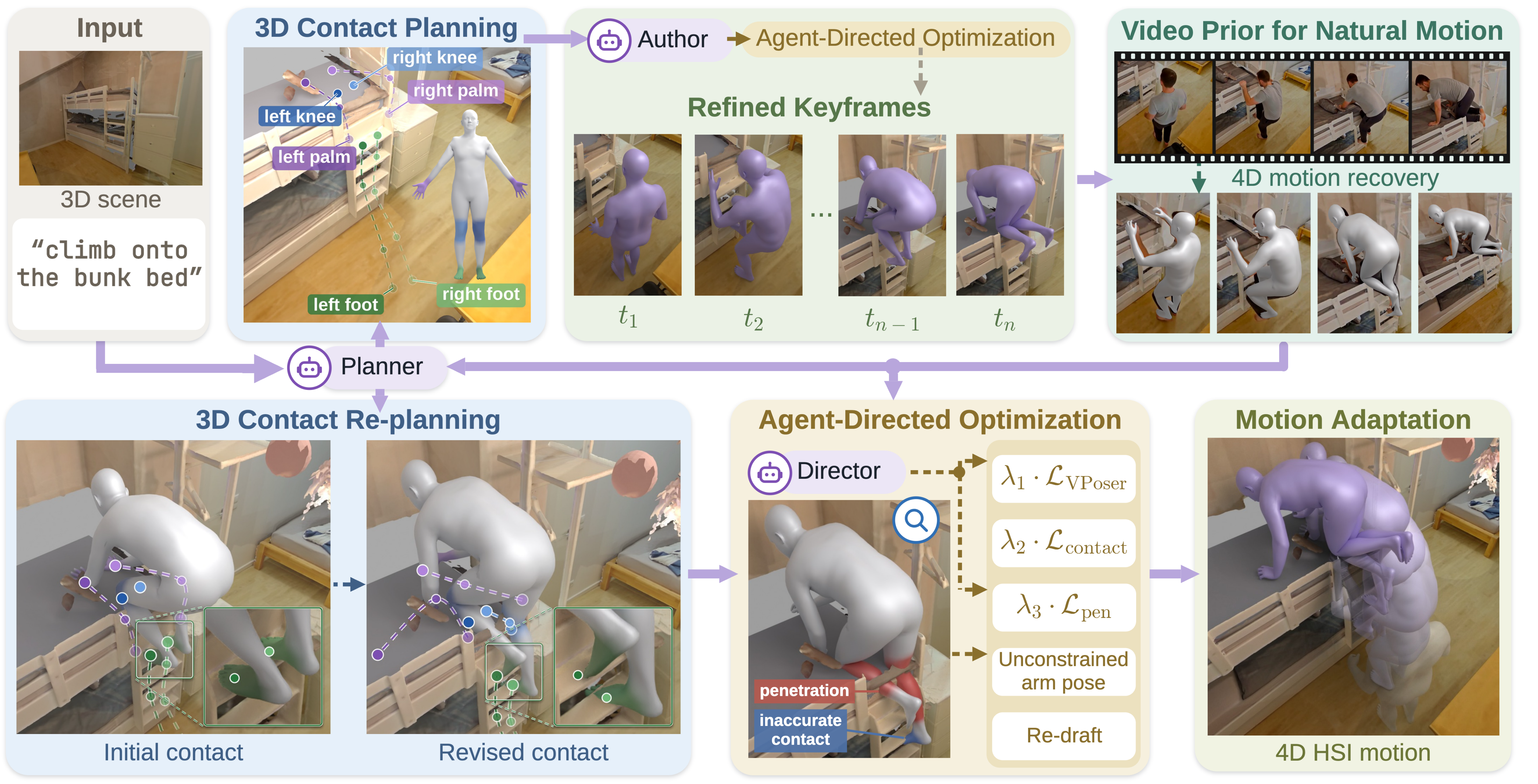}
    \caption{\textbf{Overview of CoAct.} Given a scene and an action description, we first use an LLM agent to construct 3D contact plans that specify where, how, and when the body interacts with the scene.
    The temporal phases of these contact plans are extracted as keyframes, which are refined with spatial  constraints through agent-directed optimization.
    While agentic reasoning captures semantic constraints well, it often struggles to produce natural motion. 
    We thus render our optimized 3D motion as condition signal for video model synthesis, which produces natural video motion that we recover in 4D using human motion recovery \cite{shen2024gvhmr}.
    This motion provides evidence for contact re-planning (e.g., in the example above, having the feet step on different steps rather than adopting the more unnatural pose with both feet on the same step).
    The revised 3D contact plans guide final agent-directed optimization to produce spatially consistent human-scene interactions.}
    \label{fig:overview}
\end{figure*}

%% file: sections/02_related_work.tex
\compactsection{Related Work}
\label{sec:related}

\paragraph{Human-scene interaction synthesis.}
A growing body of research focuses on human-scene interaction synthesis; we refer to~\cite{sui2026survey} for a comprehensive survey.
Early learning-based methods generate static, posed 3D humans~\cite{li2019putting,zhang2020place,hassan2021populating,zhao2022compositional}.
To synthesize dynamic interactions, various efforts have been made to combine scene-conditioned control with goal or path planning~\cite{starke2019neural,hassan2021stochastic,zhao2023synthesizing}, or to integrate language conditions~\cite{jiang2024autonomous,wang2025hsi}, learning from paired scene-motion datasets~\cite{hassan2019resolving,huang2022capturing,jiang2024scaling,wang2022humanise}.
However, as 4D ground truth is extremely challenging to capture at scale, these datasets remain very limited in scale and diversity.
This has led to various approaches aiming to incorporate generative priors.
TeSMo~\cite{yi2024generating} and ReMoGen~\cite{ye2026remogen} adapt pretrained motion priors through interaction-specific training, whereas DIP~\cite{gong2026diffusion} imposes scene constraints through optimization during denoising.
Another line of studies~\cite{li2024genzi,li2026zerohsi,cao2025avatargo,dai2026anchorhoi,lou2025zero} instead transfers image and video priors to interaction synthesis without paired 3D interaction training.
These methods combine visual generation with geometric or physical refinement; for example, GenZI~\cite{li2024genzi},  ZeroHSI~\cite{li2026zerohsi}, and AnchorHOI~\cite{dai2026anchorhoi} lift 2D pose priors from image and video foundation models.
\OURS similarly reuses pretrained generative priors, but with explicit 3D contact plans guiding both motion drafting and refinement in the input scene.

\paragraph{Contact and affordance modeling for interactions.}
Contact and affordance representations~\cite{gibson2014ecological} describe how body parts relate to surrounding geometry.
We broadly group these representations into three categories.
(1) {Static contact fields} encode contact likelihoods, relative geometry, or interaction feasibility for a pose~\cite{hassan2021populating,kim2024beyond,kulkarni2024nifty}, or body-scene proximity over motion~\cite{wang2024affordmotion}.
(2) {Dynamic contact states} describe contact evolution through per-frame labels or distances and guide motion generation~\cite{li2024controllable,diller2024cg,li2026conta}.
(3) {Structured contact plans} specify body-object relations as graphs or ordered contact steps~\cite{jia2025primhoi,xiao2024unified,li2026hoipage}.
In contrast, we propose a phased 3D contact plan that makes contact geometry and timing explicit and revisable. The plan guides motion drafting and refinement, while evidence from the generated motion further informs agentic revisions to its contact targets and intervals.

\paragraph{Agentic interaction planning and generation.}
LLMs are increasingly used to specify interaction conditions~\cite{xu2024interdreamer,zhang2025interactanything} and compose multi-step action scripts~\cite{wu2025hoifhli,wang2025sims}.
Contact-based agentic planning provides more structured guidance.
UniHSI~\cite{xiao2024unified} translates language into contact steps for a physics-based controller, while VLM-RMD~\cite{deng2026human} uses VLM-planned body-object relations to construct control goals and rewards.
PrimHOI~\cite{jia2025primhoi} combines LLM task translation with symbolic planning of contact primitives, while HOI-PAGE~\cite{li2026hoipage} uses part affordance graphs to guide video generation and 4D optimization.
Beyond initial planning, agents use visual feedback to correct motion and retry actions.
FantasyHSI~\cite{mu2026fantasyhsi} corrects motion deviations and adjusts subsequent plans, while InteractAgent~\cite{zhang2026interactagent} uses rendered outcomes and memory of earlier attempts to decide whether to retry actions.
Instead, our approach uses explicit, revisable 3D contact plans to connect agent-authored interaction strategies with a generative video prior and agent-directed geometric optimization for realistic motion synthesis.

\paragraph{Generative motion priors.}
Pretrained priors are a common source of natural human poses and movement.
Pose priors, such as VPoser~\cite{pavlakos2019expressive} and Pose-NDF~\cite{tiwari2022pose}, can regularize body and hand configurations.
Motion priors learned from captured data can support motion recovery~\cite{rempe2021humor} and generation conditioned on text, joint positions, or keyframes~\cite{tevet2022human,xie2024omnicontrol,karunratanakul2024optimizing,rempe2026kimodo}.
These priors are learned from human motion data, without paired 3D scene-interaction data, which is challenging and expensive to collect.
Thus, these priors do not natively model complex scene contacts.
General video models such as Wan~\cite{wan2025wan} and FLUX 3 Video~\cite{blackforestlabs2026flux3} capture rich visual motion, while human-specific models further enable pose-driven animation~\cite{hu2024animate,zhu2024champ,zhang2024mimicmotion}.
However, their outputs are 2D videos without explicit 3D contacts.
Recent works transfer these visual priors to 4D interactions through synthetic training data~\cite{kim2025david} or test-time video lifting~\cite{li2026zerohsi,li2026hoipage}, but video generation tends to deviate from intended scene contacts.
In contrast, \OURS distills motion priors from video models by guiding their generation with contact-optimized 3D motion drafts and then reconciles the recovered motion~\cite{shen2024gvhmr} with the scene through agent-directed optimization.

%% file: sections/03_method.tex
\makeatletter
\let\savedcvprsection\cvprsection
\def\cvprsection{\@startsection{section}{1}{\z@}%
  {-6pt plus -1pt minus -1pt}{4pt}{\large\bf}}
\makeatother
\section{Method}
\let\cvprsection\savedcvprsection
\label{sec:method}
Given a 3D scene $\mathcal{S}$ and a short action text prompt, our goal is to synthesize a human-scene interaction sequence $X=(x_1,\ldots,x_T)$ without 4D interaction supervision. Each frame $x_t$ is represented by an SMPL-X~\cite{pavlakos2019expressive} pose comprising global translation, global orientation, and articulated body and hand joint rotations.

We represent a high-level interaction strategy as a 3D contact plan $\mathcal{C}=(\mathcal{P}_1,\ldots,\mathcal{P}_K)$ that specifies where, how, and when the body interacts with the scene. Each contact phase $\mathcal{P}_k$ represents a semantic action stage and encodes its contact requirements, including the participating body parts, scene targets, contact geometry, active interval, and interaction types.

With the scene and text input, a planning agent $\mathcal{A}_{\mathrm{plan}}$ proposes contact-plan hypotheses, which a motion author uses to construct an initial motion draft $X^{\mathrm{d}}$. Representative keyframes $\mathcal{K}^{\mathrm{d}}$ are automatically selected from the draft to capture motion endpoints, sustained contact configurations, and contact transitions. Agent-directed optimization then refines these keyframes under contact and collision constraints with pose priors.

To obtain natural, continuous motion, we render the refined keyframes $\widetilde{\mathcal{K}}^{\mathrm{d}}$ to condition a pretrained video model and recover the generated motion as $X^{\mathrm{v}}$. Since the generated motion may differ from the planned contacts and timing, $\mathcal{A}_{\mathrm{plan}}$ revises the contact plan to $\mathcal{C}'$ using evidence from the video and recovered motion. The revised plan guides further agent-directed optimization and full-sequence refinement, yielding the final motion $\tilde{X}$. Figure~\ref{fig:overview} provides an overview.

\subsection{Contact-Based Interaction Representation}
\label{sec:contact-representation}
An interaction is represented as an ordered sequence of contact phases,
\begin{equation}
    \mathcal{C}=(\mathcal{P}_1,\ldots,\mathcal{P}_K),\qquad
    \mathcal{P}_k=\{c_{k,i}\}_{i=1}^{N_k},
    \label{eq:contact-plan}
\end{equation}
where each phase represents a stage of the action, $K$ is the number of phases, and $N_k$ is the number of contact requirements associated with phase $k$. Each requirement is represented as
\begin{equation}
    c_{k,i}=(b_{k,i},s_{k,i},g_{k,i},\mathcal{I}_{k,i},r_{k,i},l_{k,i}),
    \label{eq:contact-representation}
\end{equation}
where $b_{k,i}$ identifies the participating body part or surface patch, $s_{k,i}$ identifies the scene object or surface involved, while $g_{k,i}$ specifies the contact geometry on $s_{k,i}$, including a target point or admissible contact region, a surface normal, and an optional contact orientation. $\mathcal{I}_{k,i}$ specifies when the contact requirement is active within phase $k$. The interaction type $r_{k,i}$ distinguishes support, grasp, and other contact functions, while $l_{k,i}$ indicates whether the contact is required, adjustable, or forbidden under the current plan.
 
For each input, $\mathcal{A}_{\mathrm{plan}}$ proposes $H$ contact hypotheses $\{\mathcal C^{(h)}\}_{h=1}^{H}$ as coarse textual plans without explicit 3D coordinates. $\mathcal{A}_{\mathrm{plan}}$ then identifies the target objects in the scene and samples candidate contact points on the intended surfaces. The proposed contact plans are screened for geometric feasibility, including reachability, and re-plan if they fail these checks.
For plans that pass, $\mathcal{A}_{\mathrm{plan}}$ selects concrete 3D contact targets, specifying positions, surface normals, and optional contact orientations to complete the geometric attributes $g_{k,i}$.
Given these scene-grounded contact constraints, the motion author specifies root placement and articulation targets to construct a full-body motion draft $X^{\mathrm{d}}$ through forward and inverse kinematics.
If drafting fails due to an infeasible interaction strategy, the motion author can revise the motion code and retry once.

The keyframes $\mathcal{K}^{\mathrm{d}}=\{(\tau_j,x^{\mathrm{d}}_{\tau_j})\}_{j=1}^{M}$ are automatically selected from $X^{\mathrm{d}}$. Here, $\tau_j$ denotes the frame index of the $j$-th keyframe. Selection prioritizes sustained poses with the most active contacts in each phase, while also covering contact changes and motion endpoints.  
Together with the contact plan, these keyframes are passed to agent-directed optimization for refinement under contact, collision, and pose-prior constraints.

\subsection{Agent-Directed Optimization}
\label{sec:agentic-optimization}
To satisfy the planned contacts and accommodate the surrounding scene geometry, agent-authored keyframes may adopt unnatural body configurations.
Conversely, fitting these poses to a learned pose prior can alter articulation essential to the action, particularly for uncommon poses. Contact satisfaction and collision avoidance can also conflict: establishing a required contact may cause penetration elsewhere on the body, while resolving that penetration may break the contact. Different keyframes therefore present different conflicts between pose naturalness, contact requirements, and collision avoidance, making a single optimization configuration insufficient.

We therefore expose pose-prior fitting, joint preservation, geometric optimization, and local redrafting as tools to an agent director. Using numerical diagnostics and visual feedback, the director selects and configures these tools to address the constraints and failure modes of each keyframe. Given the draft keyframes $\mathcal{K}^{\mathrm{d}}$ and contact plan $\mathcal{C}$, this procedure produces refined keyframes $\widetilde{\mathcal{K}}^{\mathrm{d}}$.

\noindent\textbf{Pose-prior fitting and joint preservation.}
The director can invoke a pose-prior fitting tool that fits a frozen VPoser decoder $D$~\cite{pavlakos2019expressive} to a selected set of body positions indexed by $\mathcal{J}_{\mathrm{fit}}$ in the input pose $x_{\mathrm{in}}$. The tool optimizes the latent code $z$, root rotation $\boldsymbol{\omega}$, and translation $\mathbf{t}$:
\begin{equation}
\begin{aligned}
\min_{z,\boldsymbol{\omega},\mathbf{t}}\quad
& \lambda_{\mathrm{pos}}
\sum_{i\in\mathcal{J}_{\mathrm{fit}}}
w_i\|\mathbf{p}_i(x)-\mathbf{p}_i(x_{\mathrm{in}})\|_2^2 \\
&+\lambda_z\|z\|_2^2
+\lambda_{\mathrm{ori}}
\|\boldsymbol{\omega}-\boldsymbol{\omega}_{\mathrm{ref}}\|_2^2,
\end{aligned}
\label{eq:pose-prior}
\end{equation}
where $x$ is defined by $D(z)$ and the root transformation $(\boldsymbol{\omega},\mathbf{t})$, $\mathbf{p}_i(x)$ extracts a selected joint or surface-patch position, $w_i$ weights each positional constraint, and $\boldsymbol{\omega}_{\mathrm{ref}}$ is the initial axis-angle root rotation. Positional targets and root-orientation regularization preserve the intended action, while latent regularization encourages plausible articulation.
To retain action-specific configurations altered by fitting, the director can restore selected local joint rotations from $x_{\mathrm{in}}$ and preserve them during geometric optimization through soft regularization or freezing.

For arms without contact constraints, the director can select an action-appropriate posture and refine it using arm-only inverse kinematics, further improving naturalness. The resulting rotations can also be marked for soft preservation during geometric optimization.

\noindent\textbf{Geometric refinement.} The director uses geometric refinement to balance pose priors, contact, penetration, and joint preservation:
\begin{equation}
\begin{aligned}
\tilde{x} = \arg\min_{x \in \Omega}
& \lambda_{\mathrm{vp}} \mathcal{L}_{\mathrm{VPoser}}(x)
+ \lambda_{\mathrm{con}} \mathcal{L}_{\mathrm{contact}}(x;\mathcal{P}_k) \\
& + \lambda_{\mathrm{pen}} \mathcal{L}_{\mathrm{pen}}(x;\mathcal{S})
+ \lambda_{\mathrm{keep}} \mathcal{L}_{\mathrm{keep}}(x;\bar{x}),
\end{aligned}
\label{eq:keyframe-optimization}
\end{equation}
where $x$ contains the current keyframe's root placement and joint rotations, and $\mathcal{P}_k=\{c_{k,i}\}_{i=1}^{N_k}$ contains the corresponding phase's contact requirements. $\mathcal{L}_{\mathrm{VPoser}}$ penalizes the squared norm of the encoded body pose's latent mean. The contact loss $\mathcal{L}_{\mathrm{contact}}$ penalizes deviations from target positions and, where applicable, contact orientations. The penetration loss $\mathcal{L}_{\mathrm{pen}}$ penalizes intersections between the body and the scene, as well as self-intersections between body parts.
The soft preservation term $\mathcal{L}_{\mathrm{keep}}$ penalizes deviations of selected joint rotations from a reference pose $\bar{x}$, incorporating any restored or polished joint configurations. 
The feasible set $\Omega$ restricts selected joints to their reference rotations and root translation to prescribed bounds.
The director configures the weights $\lambda$, the preservation constraints, and the bounds in $\Omega$ for each keyframe.

\noindent\textbf{Local redrafting.}
We assess each keyframe using a shared quality gate based on contact satisfaction, penetration, pose-prior consistency, and visual quality.
When a keyframe fails the gate due to unresolved constraint conflicts, the director can revise the optimization settings or request local redrafting of the affected keyframe. During redrafting, the agent revises the pose initialization and may adjust contact targets labeled as adjustable when justified by scene geometry, while preserving fixed contacts and the intended action. 
We stop at the first candidate that passes the gate, or retain the best evaluated candidate after exhausting a bounded budget of optimization configurations and at most one redrafting attempt per keyframe.

\subsection{Contact Re-planning with a Video Prior}
While optimized keyframes satisfy geometric constraints, they do not provide natural motion transitions; we therefore use a pretrained video prior to generate continuous, realistic movement.
We render the optimized draft keyframes $\widetilde{\mathcal{K}}^{\mathrm{d}}$ from a camera view that minimizes occlusion, producing reference images $\{I_j\}_{j=1}^{M}$.
Together with the action prompt, these images condition a pretrained video model~\cite{minimax2026h3} to generate a video $V$.
The references depict key contact phases, guiding the model to generate a video that follows the specified poses while producing natural, smooth transitions between them. However, the reference images serve as guidance rather than hard constraints, and geometrically valid input poses may still appear unnatural. The generated motion may therefore differ from the initial contact plan $\mathcal{C}$. 
We combine video semantics with reconstructed 3D motion to obtain a revised plan $\mathcal{C}'$ that reflects these changes.

We recover the motion from $V$ using GVHMR~\cite{shen2024gvhmr} and match the optimized draft keyframes to video frames based on pose and projection similarity. These correspondences initialize scene alignment, yielding the scene-aligned motion $X^{\mathrm{v}}=(x^{\mathrm{v}}_1,\ldots,x^{\mathrm{v}}_{T_{\mathrm{v}}})$, where $T_{\mathrm{v}}$ is the number of recovered frames. They also provide an approximate mapping of the original contact phases onto the video timeline.

We then generate geometric contact candidates from body-part positions and velocities in $X^{\mathrm{v}}$, camera-ray intersections with scene surfaces, and nearby scene points. Rays are cast through the projected contact regions of the reconstructed body; nearby surface points provide alternatives when ray intersections are inconsistent with the reconstructed depth. These candidates suggest possible contact locations and intervals for semantic review.

$\mathcal{A}_{\mathrm{plan}}$ jointly examines $V$, the original plan $\mathcal{C}$, and the geometric candidates to identify the contact phases actually used in the generated action. It revises the participating body parts, target objects or surfaces, interaction types, and contact intervals while retaining fixed contact requirements. The initial phase alignment serves as a reference for comparison, rather than fixing the revised contact timing.

Each revised semantic contact is assigned a 3D target from the existing geometric candidates. When consistent with the video and scene evidence, the original draft target is reused to limit drift from reconstruction errors. This yields the revised contact plan $\mathcal{C}'=(\mathcal{P}'_1,\ldots,\mathcal{P}'_{K'})$, whose phases and temporal intervals are defined on the video timeline and may differ from those of $\mathcal{C}$.

From $X^{\mathrm{v}}$, we select $M_{\mathrm{v}}$ representative keyframes $\mathcal{K}^{\mathrm{v}}=\{(t_j,x^{\mathrm{v}}_{t_j})\}_{j=1}^{M_{\mathrm{v}}}$ that capture the revised contact states and transitions, including the motion endpoints. Here, $t_j$ denotes a frame index on the video timeline. Guided by  $\mathcal{C}'$, the same agent-directed optimization procedure described in Sec.~\ref{sec:agentic-optimization} refines $\mathcal{K}^{\mathrm{v}}$ into $\widetilde{\mathcal{K}}^{\mathrm{v}}$ for subsequent motion adaptation and full-sequence refinement.

\subsection{Motion Adaptation and Refinement}

We smoothly incorporate the corrections from the optimized keyframes $\widetilde{\mathcal{K}}^{\mathrm{v}}$ into the reconstructed motion $X^{\mathrm{v}}$, yielding an adapted sequence $X^{\mathrm{a}}$. Translation and global heading corrections are interpolated between keyframes, while body-tilt and joint corrections decay smoothly around each keyframe, producing a continuous trajectory that passes through the optimized poses.

Starting from $X^{\mathrm{a}}$, we jointly refine root placement and joint articulation across the sequence under the revised contact plan $\mathcal{C}'$. The optimized keyframes remain fixed:
\begin{equation}
    x_{t_j}=\tilde{x}^{\mathrm{v}}_{t_j},
    \qquad j=1,\ldots,M_{\mathrm{v}},
    \label{eq:keyframe-anchors}
\end{equation}
where $\tilde{x}^{\mathrm{v}}_{t_j}$ is the optimized pose at frame $t_j$ in $\widetilde{\mathcal{K}}^{\mathrm{v}}$. Refinement maintains the planned contacts and reduces sliding, scene penetration, and self-collision. Regularization limits deviations from $X^{\mathrm{a}}$ and encourages temporal smoothness, with an additional joint-acceleration penalty near keyframes to suppress abrupt transitions. The resulting sequence is our final motion $\tilde{X}$.

%% file: sections/04_experiments.tex
\compactsection{Experiments}
\label{sec:experiments}
\input{tables/main}

\compactparagraph{Data and setup.}
We evaluate on 20 interaction cases in real ScanNet++ scenes~\cite{yeshwanth2023scannetpp}. Each case consists of a 3D scene scan and a high-level action prompt, without ground-truth scene segmentation or paired motion annotations. Actions cover climbing, sitting and lying, exercise, and object use, often requiring multiple contact phases and changes in body support. All pretrained models remain frozen, without training or fine-tuning on evaluation scenes or interactions.

The planner, motion author, and optimization director use Claude Opus 5.5~\cite{anthropic2026claudeopus55}. MiniMax H3~\cite{minimax2026h3} generates videos conditioned on renderings of the optimized keyframes. We recover body motion using GVHMR~\cite{shen2024gvhmr} and adapt it to SMPL-X~\cite{pavlakos2019expressive}, with VPoser~\cite{pavlakos2019expressive} providing pose initialization and regularization. For each case, the planner provides at most three hypotheses with different contact strategies. Hypotheses that fail the geometric feasibility checks described in Sec.~\ref{sec:contact-representation} are rejected or revised at most once. 
We report one output selected randomly from the retained hypotheses. All methods are rendered at 30\,fps using a gray body and the same fixed camera for each case; video-based evaluations use the complete sequences.

\input{figures/qualitative_comparison}

\subsection{Comparison to Baselines}
\label{sec:baseline-comparison}
\compactparagraph{Baselines.}
We compare against TRUMANS~\cite{jiang2024scaling}, LINGO~\cite{jiang2024autonomous}, ReMoGen~\cite{ye2026remogen}, and an Agent-Only baseline. The three learned methods receive the same voxelized scene with filled object interiors and the pelvis trajectory from our draft as navigation guidance. TRUMANS receives a matched action label, LINGO the closest instruction from its training set, and ReMoGen the free-form action prompt. Agent-Only uses Opus 5.5, the same MLLM as our method, to directly generate SMPL-X motion as code from scene geometry, with at most one self-revision.

\compactparagraph{Metrics.}
We evaluate motion naturalness, semantic alignment, and geometric plausibility. Naturalness is measured by mean squared VPoser latent norm~\cite{pavlakos2019expressive} and a method-blind GPT-6 Astra judge~\cite{openai2026gpt6astra}. The former measures consistency with the learned pose prior (lower is better), while the latter assesses how natural and human-like the motion appears on a 0--100 scale. The same judge also compares our method against each baseline for naturalness and overall motion quality using side-by-side scene views and body close-ups.

Semantic alignment is measured using the VideoReward text-alignment score (TA)~\cite{liu2025videoreward} and the same VLM judge. TA is standardized using the mean and standard deviation supplied with VideoReward: a score of 0 corresponds to the normalization mean, while $-1$ indicates one standard deviation below it; higher scores indicate stronger text alignment.
The VLM judge evaluates timestamped frames from the complete sequence against a checklist derived from the action prompt and assigns a score from 0 to 100.

We measure geometric plausibility through scene penetration and self-collision.
For scene penetration, we report the mean depth over the full sequence and the percentage of frames with penetration exceeding 2\,cm. Per-frame depth is the larger of the body-to-scene and scene-to-body penetration depths, computed using the scene SDF and scan points inside the body, respectively. 
We report penetration with no allowance (the ``none'' columns in Table~\ref{tab:main}) and a 1\,cm allowance (the ``1\,cm'' columns) to accommodate small penetrations at body--scene contacts. The allowance applies only to 31 designated contact parts within 2\,cm of the scene, using the same rule for all methods.
For self-collision, we report the mean percentage of self-intersecting body vertices detected by TUCH~\cite{muller2021tuch}, sampled every second frame.

\compactparagraph{Perceptual study.}
We conducted a perceptual study with 20 participants evaluating three aspects: (1) text following, including semantic alignment and task completion; (2) physical plausibility, including scene penetration, and unnatural body distortions; and (3) overall motion quality, emphasizing naturalness and human-like movement. Each participant evaluates 10 randomly sampled cases, rated 20 individual clips on a five-point scale and compared 20 pairs of motions across these three criteria.

\input{tables/preference}

\compactparagraph{Results.}
Table~\ref{tab:main} shows that \OURS outperforms all three learned baselines across all metrics, in particular in semantic alignment, with a $77.1\%$ improvement in the VLM score and a TA score of $-0.57$ versus $-1.11$, compared with the best baseline on each metric. These gains highlight our ability to realize complex interactions.
Agent-Only achieves lower scene penetration but often adopts distorted body configurations, as indicated by the highest self-collision percentage ($2.52\%$ vs.\ $0.07\%$ for ours) and VPoser latent norm ($38.2$ vs.\ $11.6$ for ours) among all methods. In contrast, \OURS achieves comparable scene penetration with the contact allowance while producing substantially more natural motion.

The user study further highlights these differences. Participants rate \OURS highest on all three criteria (Table~\ref{tab:main}), with pairwise preferences of $96.8\%$ for text following, $94.1\%$ for physical plausibility, and $97.1\%$ for overall quality (Table~\ref{tab:preference}).

Figure~\ref{fig:qualitative-comparison} shows representative sequences for entering a bathtub and performing sit-ups on an ab bench. In the bathtub example, the three learned baselines follow the provided pelvis trajectory to produce a sitting motion, but their legs pass through the bathtub wall rather than lifting over the rim and stepping inside. 
Agent-Only attempts the stepping action but introduces distorted leg configurations and severe self-penetration. In contrast, \OURS adapts the motion to the scene geometry, producing natural movement with smooth transitions of support between the feet, hands, and hips.

The sit-up example demonstrates our ability to synthesize uncommon, complex interactions in challenging scene geometry. The learned baselines largely stand or sit without performing the exercise, while Agent-Only places the foam roller above the thighs, leaving the lower legs and feet unsupported. In contrast, \OURS positions the legs between the padded rollers and generates coordinated torso motion, producing recognizable, appropriately supported sit-ups.

\subsection{Ablation Studies}
\label{sec:ablations}
\input{tables/ablation}
We ablate contact re-planning, 3D grounding of the video prior, agent-directed optimization, and the video prior itself to assess their contributions under the same evaluation metrics (Table~\ref{tab:ablation}).

\compactparagraph{Contact re-planning.}
We disable contact re-planning by optimizing the recovered motion with the contacts specified in the original draft, adjusting only their timing to match the video. Thus, even when the generated motion uses a different support surface or contact location, the optimizer still pulls the body toward the original targets.
As shown in Table~\ref{tab:ablation}, removing re-planning increases both penetration and the VPoser latent norm and reduces text alignment. These results highlight the importance of revising contact constraints to accommodate the motion produced by the video prior.

\compactparagraph{Video motion without 3D grounding.}
\emph{Video only} generates an interaction video conditioned on start- and end-pose images produced by GPT Image 2~\cite{openai_gptimage2}, recovers motion using GVHMR~\cite{shen2024gvhmr}, and aligns it to the scene scan using MoGe-2 depth~\cite{wang2026moge}. This variant omits both 3D draft keyframe guidance and contact grounding. Without intermediate keyframe guidance, motion can deviate from the intended action, reducing TA from $-0.57$ to $-1.07$. Moreover, depth-based alignment alone does not enforce the required scene contacts, resulting in substantial penetration.

\compactparagraph{Agent-directed optimization.}
Replacing agent-directed optimization with a fixed default configuration degrades performance across all metrics. This highlights the importance of adapting optimization strategies to each keyframe's varied, potentially conflicting constraints.

\compactparagraph{No video prior.}
We adapt $X^{\mathrm{d}}$ to $\widetilde{\mathcal{K}}^{\mathrm{d}}$ and apply the same full-sequence refinement without video generation or motion recovery.
Although scene penetration decreases, agent-authored drafts achieve this partly through self-intersecting poses: self-collision rises from $0.07\%$ to $0.27\%$, while the VPoser latent norm increases from $11.6$ to $22.3$, highlighting the video prior's contribution to pose naturalness.

%% file: tables/main.tex
\begin{table*}[t]
\centering
\renewcommand{\arraystretch}{0.96}
\setlength{\aboverulesep}{1.5pt}
\setlength{\belowrulesep}{2pt}
\caption{\textbf{Comparison to baselines.} Averages over 20 interaction cases. 
User study ratings range from 1-5. Our method achieves the best naturalness and user ratings, with joint-best semantic alignment; lower penetration can instead result from severely contorted poses that avoid collisions in Agent-Only or stationary outputs that omit the requested interactions in ReMoGen.}
\label{tab:main}
\setlength{\tabcolsep}{3.2pt}
\resizebox{\textwidth}{!}{%
\begin{tabular}{l cc cc ccccc ccc}
\toprule
& \multicolumn{2}{c}{Naturalness} & \multicolumn{2}{c}{Semantics} & \multicolumn{5}{c}{Penetration} & \multicolumn{3}{c}{User study} \\
\cmidrule(lr){2-3}\cmidrule(lr){4-5}\cmidrule(lr){6-10}\cmidrule(lr){11-13}
& VPoser $\|z\|^2\downarrow$ & VLM$\uparrow$ & TA$\uparrow$ & VLM$\uparrow$ & \multicolumn{2}{c}{Mean (cm)$\downarrow$} & \multicolumn{2}{c}{Frames $>$2\,cm (\%)$\downarrow$} & Self (\%)$\downarrow$ & Text$\uparrow$ & Phys.$\uparrow$ & Quality$\uparrow$ \\
& & & & & none & 1\,cm & none & 1\,cm & & & & \\
\midrule
TRUMANS~\cite{jiang2024scaling} & 22.3 & 55.5 & -1.21 & 30.9 & 4.07 & 3.45 & 53.1 & 45.0 & 1.49 & 2.10 & 1.96 & 2.53 \\
LINGO~\cite{jiang2024autonomous} & 21.1 & 58.6 & -1.11 & 33.3 & 4.34 & 3.62 & 72.2 & 50.4 & 1.67 & 2.07 & 2.85 & 3.18 \\
ReMoGen~\cite{ye2026remogen} & 19.1 & 59.0 & -1.30 & 42.8 & 2.38 & 2.11 & 43.4 & 35.8 & 0.42 & 2.04 & 1.59 & 1.90 \\
Agent-Only (Opus 5.5) & 38.2 & 56.8 & -0.67 & \textbf{75.8} & \textbf{2.01} & \textbf{1.33} & \textbf{34.8} & \textbf{25.7} & 2.52 & 4.35 & 3.29 & 2.78 \\
\midrule
\OURS (Ours) & \textbf{11.6} & \textbf{64.8} & \textbf{-0.57} & \textbf{75.8} & 2.25 & 1.50 & 48.8 & 29.0 & \textbf{0.07} & \textbf{4.78} & \textbf{4.24} & \textbf{4.46} \\
\bottomrule
\end{tabular}}
\end{table*}

%% file: figures/qualitative_comparison.tex
\begin{figure*}[!tp]
    \centering
    \includegraphics[width=\textwidth,height=\textheight,keepaspectratio]{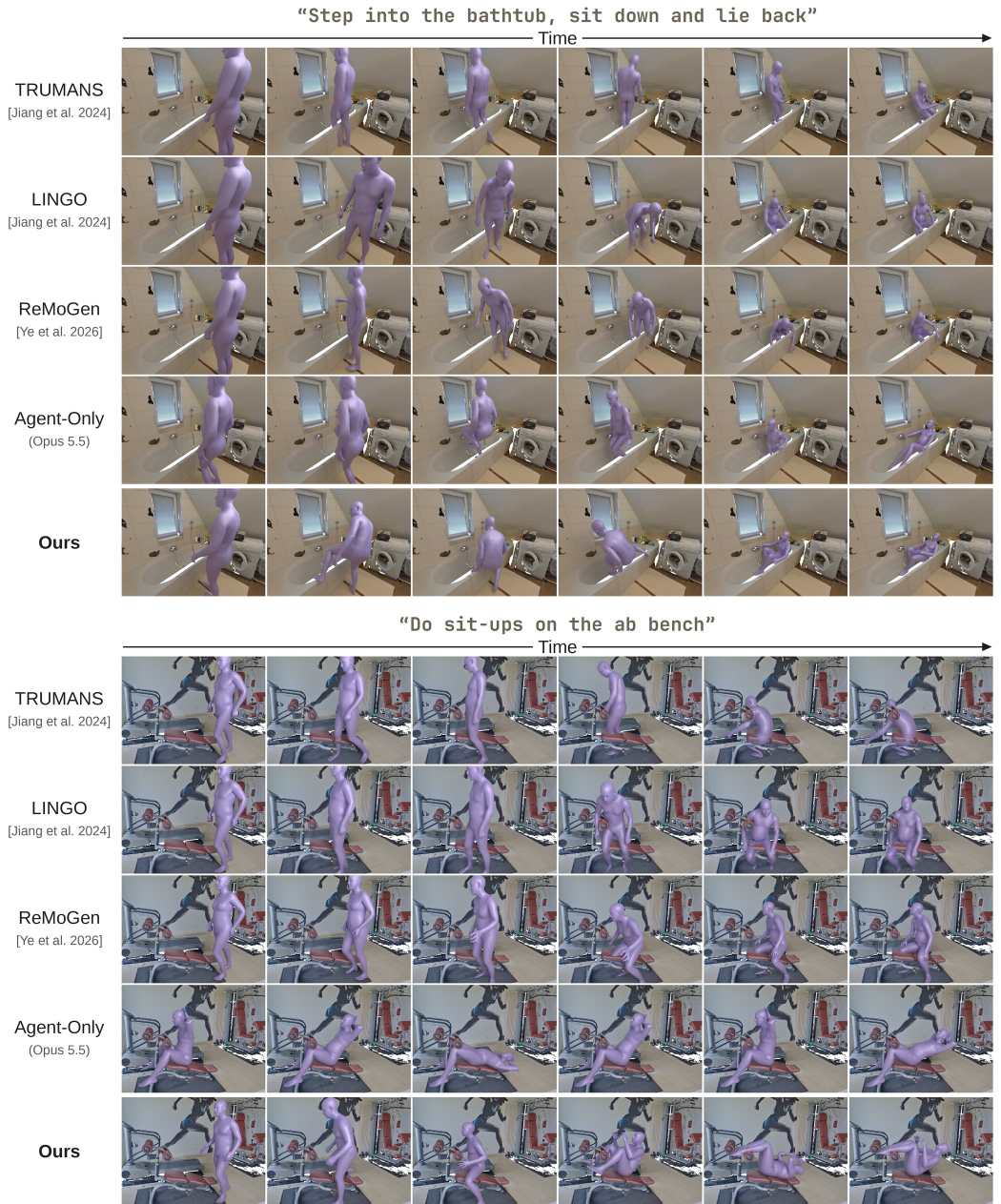}
    \caption{\textbf{Qualitative comparison.} We compare TRUMANS~\cite{jiang2024scaling}, LINGO~\cite{jiang2024autonomous}, ReMoGen~\cite{ye2026remogen}, an Agent-Only baseline using Opus 5.5, and CoAct (Ours). The prompts are ``Step into the bathtub, sit down and lie back'' (top) and ``Do sit-ups on the ab bench'' (bottom).
    Our method produces natural, task-aligned motions with coordinated support transitions and accurate scene contacts.}
    \label{fig:qualitative-comparison}
\end{figure*}

%% file: tables/preference.tex
\begin{table}[t]
\centering
\renewcommand{\arraystretch}{0.90}
\setlength{\aboverulesep}{1.2pt}
\setlength{\belowrulesep}{1.5pt}
\caption{\textbf{Pairwise preference for \OURS.} Percentage of votes preferring our motion over each baseline shown side by side. \OURS is strongly preferred across all comparisons.}
\label{tab:preference}
\setlength{\tabcolsep}{3pt}
\small
\begin{tabular}{l ccc c}
\toprule
& \multicolumn{3}{c}{User study} & \multirow{2}{*}{VLM} \\
\cmidrule(lr){2-4}
Ours vs. & Text & Phys. & Quality & \\
\midrule
TRUMANS~\cite{jiang2024scaling} & 100.0 & 98.8 & 100.0 & 94.7 \\
LINGO~\cite{jiang2024autonomous} & 98.8 & 92.9 & 98.8 & 89.5 \\
ReMoGen~\cite{ye2026remogen} & 100.0 & 98.8 & 98.8 & 86.8 \\
Agent-Only (Opus 5.5) & 88.2 & 85.9 & 90.6 & 60.5 \\
\midrule
All & 96.8 & 94.1 & 97.1 & 82.9 \\
\bottomrule
\end{tabular}
\end{table}

%% file: tables/ablation.tex
\begin{table}[t]
\centering
\renewcommand{\arraystretch}{0.96}
\setlength{\aboverulesep}{1.5pt}
\setlength{\belowrulesep}{2pt}
\caption{\textbf{Ablation study} on contact re-planning, 3D grounding,  video prior, and agent-directed optimization. 
}
\label{tab:ablation}
\setlength{\tabcolsep}{2.5pt}
\resizebox{\columnwidth}{!}{%
\begin{tabular}{l cc cc ccccc}
\toprule
& \multicolumn{2}{c}{Naturalness} & \multicolumn{2}{c}{Semantics} & \multicolumn{5}{c}{Penetration} \\
\cmidrule(lr){2-3}\cmidrule(lr){4-5}\cmidrule(lr){6-10}
& VPoser & VLM & TA & VLM & \multicolumn{2}{c}{Mean (cm)$\downarrow$} & \multicolumn{2}{c}{$>$2\,cm (\%)$\downarrow$} & Self \\
& $\|z\|^2\downarrow$ & $\uparrow$ & $\uparrow$ & $\uparrow$ & none & 1\,cm & none & 1\,cm & (\%)$\downarrow$ \\
\midrule
w/o re-plan & 12.6 & 63.9 & -0.65 & \textbf{75.8} & 2.71 & 1.95 & 59.7 & 33.2 & 0.09 \\
Video only & 16.0 & 57.8 & -1.07 & 43.9 & 4.47 & 4.08 & 78.9 & 60.0 & 0.26 \\
w/o video & 22.3 & 61.6 & -0.78 & \textbf{75.8} & 2.27 & 1.59 & \textbf{42.3} & \textbf{25.7} & 0.27 \\
w/o agentic opt. & 13.6 & 62.8 & -0.59 & 75.5 & 2.77 & 2.03 & 59.9 & 39.7 & 0.12 \\
\midrule
\OURS & \textbf{11.6} & \textbf{64.8} & \textbf{-0.57} & \textbf{75.8} & \textbf{2.25} & \textbf{1.50} & 48.8 & 29.0 & \textbf{0.07} \\
\bottomrule
\end{tabular}}
\end{table}

%% file: sections/05_conclusion.tex
\compactparagraph{Limitations.}
Our geometric constraints do not explicitly model dynamics or force balance and therefore cannot guarantee physically executable motion. 
Additionally, although the strong 3D conditioning helps significantly with video synthesis, and our method can recover from occasional video generation failures (e.g., strong viewpoint changes, lack of synthesized human) through automated checks and regeneration with different seeds or reference views, retries are limited and our method nonetheless relies on the video model performance in synthesizing natural motions. 

\compactsection{Conclusion}
We presented CoAct, an agent-guided approach for human-scene interaction synthesis through explicit, revisable 3D contact plans. 
By specifying where, how, and when the body interacts with the scene across contact phases, this representation translates high-level interaction intent into concrete geometric requirements for motion drafting and refinement. Agents construct and revise these plans using scene geometry and generated motion evidence, adapting contact relationships and timing while preserving the intended action. A video prior and agent-directed optimization support the realization of these plans as natural, scene-grounded motion. Experiments across diverse real-world cases demonstrate CoAct's ability to synthesize complex interactions with natural movement and geometric consistency.

%% file: sections/07_supplementary.tex
We first show how different contact plans yield different motions for the same action (Sec.~\ref{sec:supp-hypotheses}).
We present additional qualitative comparisons in scanned scenes (Sec.~\ref{sec:supp-additional-results}) and evaluate generalization to synthetic scenes (Sec.~\ref{sec:supp-synthetic}).
Next, we describe implementation details, computational cost, and the user study (Sec.~\ref{sec:supp-implementation}), then detail the ablation variants (Sec.~\ref{sec:supp-ablations}).
At last, we examine how agent budget and LLM choice affect the results (Sec.~\ref{sec:supp-agent-budget-llm}).

\section{Multiple Contact-Plan Hypotheses}
\label{sec:supp-hypotheses}
\begin{figure*}[!b]
    \input{figures/supp_shelf_hypotheses}
\end{figure*}

\paragraph{Contact Strategies and Motion Drafts}
The same action can often be performed with different contacts. The planning agent $\mathcal{A}_{\mathrm{plan}}$ first inspects the scene image and measured scene points, then proposes up to three hypotheses. These hypotheses differ in the body parts used, the parts or sides of the objects they touch, and the distribution of support across phases. We treat small shifts in contact location, changes in facing direction, or grip rotations alone as variations of the same strategy. All hypotheses follow the same user instruction and use supports available in the scene. The planner returns fewer hypotheses if the scene permits fewer distinct strategies. Each hypothesis specifies contacts for all phases, and we draft, ground, and refine it independently.

\paragraph{Hypothesis Results and Selection}
Fig.~\ref{fig:supp-shelf-hypotheses} shows the three ways \OURS climbs the shelf. All three complete the action with different supports, yielding distinct motions. In the main evaluation, we report one randomly selected output from the retained hypotheses.

\section{Additional Qualitative Results}
\label{sec:supp-additional-results}

\input{figures/supp_qualitative_comparison_revised}

Fig.~\ref{fig:supp-qualitative-comparison} shows two additional interactions in scanned scenes: dropping backwards into a beanbag and climbing a steel ladder. For the beanbag prompt, the learned baselines sit on the front edge, while Agent-Only and \OURS both finish reclined in the beanbag. Our generation is more natural than the Agent-Only generation.
In the second interaction, TRUMANS and LINGO stop at the foot of the steel ladder, while ReMoGen and Agent-Only move upward without consistent rung contact. 
With \OURS, the person uses alternating hand and foot contacts to climb rung by rung and then reaches up at the top.
We show the complete motions in the supplementary video.

\section{Generalization to Synthetic Scenes}
\label{sec:supp-synthetic}

\input{figures/supp_synthetic_comparison}
\input{tables/synthetic_revised}
To test generalization beyond scans, we evaluate \OURS on five cases in textured synthetic scenes from Sketchfab. We provide each scene in the same input format as a scan and use the same pipeline.

These scenes are harder to interact with than real scans. These objects are modeled for appearance, so their proportions and functional surfaces, such as seats, steps, and footholds, are often less suited to the human body than real furniture. \OURS still produces natural interactions that follow the prompts, and the overall trends are consistent with the main comparison (Table~\ref{tab:synthetic}). Fig.~\ref{fig:supp-synthetic-comparison} shows two examples. \OURS uses planned handholds and foot placements to climb up and sit on the elevated seats of the jeep and the tricycle; the learned baselines, however, do not reach either seat.

\section{Implementation Details}
\label{sec:supp-implementation}

\subsection{Quality Checks and Failure Handling}
\label{sec:supp-quality-gates}
To handle failures in the foundation models used, \OURS automatically checks the output of each stage and retries when a check fails.
Three rules are applied across all stages.
\emph{(i) Local repair first.} \OURS uses the smallest repair that can resolve the failure, for example by editing a line of the motion program, redrafting a single keyframe instead of the whole draft, or regenerating the video with the existing plan.
\emph{(ii) Bounded budgets.} Each repair is given a fixed budget, typically one retry (Table~\ref{tab:supp-quality-gates}).
\emph{(iii) Fallback instead of termination.} Once a stage exhausts its budget, the pipeline continues with the best candidate evaluated at that stage or with the previous stage's output. A hypothesis stops only if planning or video generation fails.

\paragraph{Keyframe quality gate.}
\OURS uses the same quality gate for draft and video keyframes. The gate evaluates four scores.
\emph{Penetration} measures how far the body penetrates the scene or itself beyond the allowance at contact body parts.
\emph{Contact} measures the distance of each planned contact to its target.
We also use the \emph{VPoser} pose-prior score and a \emph{VLM} score from 0 to 100 for the rendered pose in the scene.
A keyframe is rejected if it meets any of the following conditions:
\begin{itemize}\setlength{\itemsep}{0pt}
    \item scene penetration beyond the contact allowance exceeds 3\,cm, or a limb passes through the scan;
    \item self-penetration exceeds 3\,cm;
    \item a planned contact is more than 2\,cm from its target (3\,cm for seated support contacts);
    \item both the VLM and the VPoser scores fall below 60.
\end{itemize}
The director agent first searches over optimization settings for each rejected keyframe. The director requests a local redraft only when one of the following failures persists after the search and further optimization is unlikely to resolve it:
\begin{itemize}\setlength{\itemsep}{0pt}
    \item penetration deeper than 6\,cm or a limb that continues to cross the scan;
    \item self-penetration deeper than 5\,cm;
    \item a contact error above 10\,cm;
    \item both VLM and VPoser below 60;
    \item for draft keyframes only, a VLM score below 60 and a torso twist of more than $45^\circ$ from the draft pose.
\end{itemize}
The agent discards a repair candidate if both its VPoser and VLM scores fall below 60 and the original pose did not fail this joint criterion. 
The best pose is then selected from the remaining candidates, which may include the draft pose and poses obtained through optimization, settings search, and redrafting.

\begin{table*}[t]
\centering
\small
\setlength{\tabcolsep}{4pt}
\renewcommand{\arraystretch}{1.12}
\caption{\textbf{Quality checks and failure handling per stage.} Budgets are per hypothesis unless stated otherwise.  The last two columns report pass rates across the evaluation cases on the first attempt and after automatic failure handling.}
\label{tab:supp-quality-gates}
\begin{tabularx}{\textwidth}{@{}>{\raggedright\arraybackslash}p{2.3cm} >{\raggedright\arraybackslash}X >{\raggedright\arraybackslash}X >{\raggedright\arraybackslash}p{3.0cm} r r@{}}
\toprule
Stage & Check & On failure & Budget / fallback & First & After \\
\midrule
Contact planning &
The proposed contact hypotheses are valid plans (body parts, scene objects, phases) &
$\mathcal{A}_{\mathrm{plan}}$ is re-prompted with the validation error &
At most 3 hypotheses per input; 2 re-prompts, then planning fails &
73.7\% & 100\% \\
\addlinespace
Feasibility screening &
Each hypothesis is geometrically feasible, including reachability (nearest candidate target no farther than the fully stretched limb chain plus 5\,cm) &
$\mathcal{A}_{\mathrm{plan}}$ re-plans the hypothesis with the failure reason &
1 re-plan per hypothesis; then the hypothesis is dropped &
94.9\% & 100\% \\
\addlinespace
3D contact targets &
Each selected target lies on the intended scene surface (VLM check of the candidate surface; target within 5\,cm of the scan) &
Candidate surface re-predicted with feedback; local scene completion where the scan has holes; target re-selected &
1 retry; unresolved targets trigger the drafting retry below &
90.1\% & 99.4\% \\
\addlinespace
Motion drafting &
The motion code runs and the draft realizes the planned interaction strategy (VLM review of representative frames) &
Code errors: local edit of the failing lines; infeasible strategy: the motion author revises the code and retries &
1 retry per hypothesis; then the best draft continues &
85.3\% & 97.1\% \\
\addlinespace
Agent-directed optimization, draft keyframes &
Keyframe quality gate &
The director revises the optimization settings, then requests local redrafting of the keyframe &
Bounded set of settings + 1 redraft per keyframe; best candidate kept &
62.9\% & 77.9\% \\
\addlinespace
Video generation &
The person is detected in $\geq$60\% of sampled frames; the camera is static (drift $\leq$4\,px, no jump $>$15\,px) and matches the rendered reference view &
Regenerate with a new seed from the next-best camera view &
2 retries; then the hypothesis stops &
78.1\% & 96.9\% \\
\addlinespace
Motion recovery &
The recovered body overlaps the video person and not a distractor &
Mask the distractor and recover again &
2 attempts; then the video counts as failed and is regenerated as above &
100\% & 100\% \\
\addlinespace
Contact re-planning &
The revised plan $\mathcal{C}'$ retains the fixed contact requirements, and each revised contact is grounded on the target object by a geometric candidate &
$\mathcal{A}_{\mathrm{plan}}$ revises again; local scene completion for contacts without a scanned surface &
1 retry; contacts that still cannot be grounded get no target &
95.1\% & 98.4\% \\
\addlinespace
Agent-directed optimization, video keyframes &
Keyframe quality gate &
As for draft keyframes; a still-failing keyframe is replaced by its matched draft keyframe if that has the same contacts and scores better &
As for draft keyframes &
89.0\% & 97.5\% \\
\bottomrule
\end{tabularx}
\end{table*}

\paragraph{Pass rate.}
Table~\ref{tab:supp-quality-gates} reports pass rates for each stage across the 20 evaluation cases. As shown in the table, most outputs pass on the first attempt, and automatic repair resolves nearly all remaining failures.
Many draft keyframes that still fail the gate miss a threshold only slightly and look plausible. The best candidate for each keyframe is passed to the video stage, which resolves most of these failures.
With these fallbacks, the pipeline can produce a valid motion even when individual model calls fail or return incorrect outputs.

\begin{table*}[t]
\centering
\small
\setlength{\tabcolsep}{4pt}
\renewcommand{\arraystretch}{1.12}
\caption{\textbf{Geometric refinement terms and settings.} We list the default weights in Eq.~(4) and the search ranges the director can use for each term or bound when a keyframe fails the quality gate.}
\label{tab:supp-optimization-terms}
\begin{tabularx}{\textwidth}{@{}>{\raggedright\arraybackslash}p{3.3cm} >{\raggedright\arraybackslash}X >{\raggedright\arraybackslash}p{2.6cm} >{\raggedright\arraybackslash}p{3.4cm}@{}}
\toprule
Term / setting & Description & Default & Search range \\
\midrule
$\mathcal{L}_{\mathrm{VPoser}}$ & Squared norm of the encoded body pose's latent mean & $10^{-3}$ & fixed \\
$\mathcal{L}_{\mathrm{contact}}$ & Distance of each contact point to its target, plus the normal and orientation alignment & 10 & fixed; contact accuracy is itself a gate condition \\
\addlinespace
\multicolumn{4}{@{}l}{{Penetration} $\mathcal{L}_{\mathrm{pen}}$} \\
\quad $\mathcal{L}_{\mathrm{sdf}}$ & Body points inside the scene SDF, for the limbs that carry contacts & 50 & 25--400 \\
\quad $\mathcal{L}_{\mathrm{harm}}$ & No new penetration: body parts other than the contact limbs may not end deeper in the scene than in the input pose & 200 & fixed; protection term \\
\quad $\mathcal{L}_{\mathrm{sdf\_body}}$ & Scan points inside the body mesh (thin scanned parts that the SDF misses) & 0 (off) & 0--1000 \\
\quad $\mathcal{L}_{\mathrm{cross}}$ & Limb bones crossing a thin scan surface: hinge on the crossed plane, margin 1.5\,cm & 20 & 0--100; margin 0.5--3\,cm \\
\quad $\mathcal{L}_{\mathrm{self}}$ & Self-penetration between torso, arms and legs beyond a 2\,cm tolerance & 0.01 & 0--0.05 \\
\addlinespace
$\mathcal{L}_{\mathrm{keep}}$ & Geodesic distance of each joint rotation to the reference pose; stronger on the spine and head, weaker on limbs that still miss a contact or penetrate the scene & 0.01 & fixed; any subset of the 21 body joints may be frozen \\
\addlinespace
Rigid placement bounds & Maximum root translation and rotation & 10\,cm, $10^\circ$ & 5--15\,cm, $5$--$15^\circ$ \\
Support root shift & Root translation freed when a support contact starts far from its target & 0 & 0--15\,cm \\
Seated allowance & Depth that seated support regions may sink into the support surface & 3\,cm & 0--3\,cm \\
\bottomrule
\end{tabularx}
\end{table*}

\subsection{Agent-Directed Optimization Settings}
\label{sec:supp-optimization-settings}

To handle varying keyframe constraints, \OURS uses an agent to search for optimization settings tailored to each quality-gate failure.
Draft and video keyframes use the same optimization settings. Only the input pose and contact plan differ.

\emph{Rigid placement.} All joint rotations are fixed and the root rotation and translation are optimized to reduce scene penetration. The loss weight is set to 200 and a weight of 200 is added on the 32 deepest points. The root translation and rotation are bounded by 10\,cm and $10^\circ$, respectively (Adam, learning rate $5\cdot10^{-3}$, 400 iterations).

\emph{Geometric refinement.} Then Eq.~\eqref{eq:keyframe-optimization} is optimized over the joint and root rotations, with root translation fixed (SGD, learning rate $5\cdot10^{-3}$, momentum 0.9, 400 iterations). Table~\ref{tab:supp-optimization-terms} lists the loss terms and their default weights.

\emph{Prior projection.} The refined pose is projected onto the VPoser manifold (250 iterations). 
If any joint rotations differ from their projected values by more than \(12^\circ\), up to four of those rotations are adjusted toward their projected values in a single contact-aware correction (400 iterations), with the contact and penetration terms kept active.

Contacts are measured on the body surface, using the palm or sole center for each hand or foot and the corresponding surface patch for other body parts.

\noindent\textbf{Director options.}
Beyond these defaults, the director has the following tools:
\begin{itemize}\setlength{\itemsep}{0pt}
    \item \emph{Pose-prior fitting.} In Eq.~\eqref{eq:pose-prior}, VPoser is fitted to the pelvis, palm, and sole positions of the input pose using weights 5, 1, 1, 1, 1. We run Adam for 500 iterations at a learning rate of 0.03, followed by 50 L-BFGS iterations. The agent then restores the selected joints or limbs from the input pose.
    \item \emph{Joint preservation}: selected joints are softly preserved through $\mathcal{L}_{\mathrm{keep}}$ or frozen during refinement.
    \item \emph{Arm posture}: for an arm without contact, an action-appropriate posture refined with arm-only inverse kinematics, then softly preserved.
    \item \emph{Settings search}: the bounded weights and bounds in Table~\ref{tab:supp-optimization-terms}.
    When a keyframe fails the gate, the search first evaluates settings that the director proposes for that failure. For example, the director can increase the penetration weight or strengthen the crossing term when a limb passes through the scan.
    Candidates are ranked first by the number of failed checks and then by the remaining penetration and contact excess.
    \item \emph{Local redrafting.} The director agent uses this option when a failure persists after settings search and is unlikely to be resolved by optimization (Sec.~\ref{sec:supp-quality-gates}).
\end{itemize}

\subsection{Computational Cost}
\label{sec:supp-cost}
Table~\ref{tab:supp-cost} reports the mean cost per stage for a single contact-plan hypothesis, computed from the logs of the 20 evaluation cases.
We run MiniMax-H3 Ref2VA on two A100 GPUs to generate 5\,s clips with 50 denoising steps. Video generation takes about 22\,min with three keyframe references and 62\,min with eight. Each other GPU stage uses one GPU.
All agents use Claude Opus 5.5. We compute costs at API list prices per million tokens (\$4 for inputs, \$8 for one-hour cache writes, \$0.20 for cache reads, and \$20 for outputs, including thinking tokens).

Each hypothesis takes 2.7\,h on average (1.8--3.8\,h), with video generation accounting for the largest share (about 29\%). A hypothesis uses an average of 25 model calls (10--50) and costs about \$8 (\$3.5--14). The director agent coordinating the case adds a few tens of cents per hypothesis.
The two keyframe stages vary most in cost because they depend on how many keyframes fail the quality gate. With the default settings, fitting, optimizing, and checking the draft keyframes takes about 25\,min and 9 model calls on average, mostly to obtain VLM scores. For each failing keyframe, the settings search takes about 12\,min and 1.2 model calls on average. Redrafting adds one re-authoring call that takes about 2\,min on average (0.6--4.5\,min). When all video keyframes pass (10 of the 20 cases), processing them from the recovered motion takes about 8\,min on average and requires no model calls.
Optimization settings for failing keyframes are searched in parallel, so stage runtime grows sublinearly with the number of failures.

\begin{table}[t]
\centering
\small
\setlength{\tabcolsep}{3pt}
\caption{\textbf{Cost of one hypothesis.} We report the mean for each stage across the evaluation cases. Token counts are shown as input / output, with cache writes and reads included in the input count. The total is the mean of the per-hypothesis totals. $^\dagger$One attempt on two GPUs.}
\label{tab:supp-cost}
\begin{tabular}{@{}lrrr@{}}
\toprule
Stage & Time & Calls & Tokens (k) \\
\midrule
Contact planning (per case) & 4\,min & 1.3 & 33 / 30 \\
Motion drafting & 27\,min & 3.2 & 229 / 107 \\
Draft keyframes + opt. & 42\,min & 13.9 & 228 / 22 \\
Video view and prompt & 4\,min & 1.2 & 16 / 2 \\
Video generation$^\dagger$ & 42\,min & -- & -- \\
Motion recovery & 7\,min & -- & -- \\
Contact re-planning & 2\,min & 1.3 & 43 / 10 \\
Video keyframes + opt. & 19\,min & 2.3 & 40 / 5 \\
Full-sequence refinement & 5\,min & -- & -- \\
\midrule
Total per hypothesis & 2.7\,h & 25 & 599 / 176 \\
Cost per hypothesis & \multicolumn{3}{r}{\$8 (\$3.5--14)} \\
\bottomrule
\end{tabular}
\end{table}

\subsection{User Study}
\label{sec:supp-user-study}

We compare \OURS with the four baselines on 10 randomly selected cases. For each case, we render all motions from the same camera and show them with the text description, omitting method labels.
The online study has two parts, each with 20 videos.
In the first part, we randomly assign each participant one of five balanced subsets of the 50 clips. Participants rate individual motions from 1 (very poor) to 5 (excellent).
In the second part, participants choose the better of two side-by-side motions, one from \OURS and one from a baseline. We balance the position of \OURS across items.
We randomize the video order for each participant and ask three questions per video:
\begin{itemize}\setlength{\itemsep}{0pt}
    \item \emph{Text following}: how well does the motion follow the text description?
    \item \emph{Physical plausibility}: is the motion free of body parts passing through objects, floating or sliding, and distorted body poses?
    \item \emph{Overall quality}: how natural and human-like does the motion look overall?
\end{itemize}

\paragraph{Ethics and anonymity.}
The study involved unpaid volunteers only. We showed only rendered body models in scanned scenes and collected no personal information. We analyzed the anonymous responses in aggregate.

\section{Ablation Implementation Details}
\label{sec:supp-ablations}
\input{figures/supp_ablation_bunk_revised}
Fig.~\ref{fig:supp-ablation-bunk} compares the ablated variants with the full method on the bunk-bed case.

\subsection{Without Contact Re-planning}
\label{sec:supp-no-replanning}
We optimize the recovered video motion using the original draft contacts. After aligning the video keyframes with the scene, we assign each one the contacts and 3D targets of its nearest draft keyframe. We retime the draft contact intervals by piecewise-linear interpolation between matched keyframes.
Keyframe optimization, motion fitting and full-sequence refinement are the same as in the full method.
When the draft contacts no longer match the recovered motion, optimization still pulls the body toward the original targets. Fig.~\ref{fig:supp-ablation-bunk}  (w/o re-plan) shows distorted poses and floating during transitions, such as when the legs hang off the ladder.

\subsection{Video Motion without 3D Grounding}
\label{sec:supp-video-only}
When we condition the video model on only a scene photo and the text prompt, it rarely produces the requested interaction. The camera often moves, the scene changes, or the person is absent or performs a different action.
We therefore use GPT Image 2~\cite{openai_gptimage2} to generate the start and end frames and condition the video model on both. This preserves the camera view and keeps the person in the scene. Fig.~\ref{fig:supp-ablation-bunk} (Video only) shows the remaining motion errors, including abrupt jumps toward the end pose or skipped climbing steps.
We recover the motion with GVHMR~\cite{shen2024gvhmr} and align it to the scan using MoGe-2~\cite{wang2026moge} depth, omitting contact grounding and optimization. In the bunk-bed case, the aligned body floats above the bed and passes through it.

\subsection{Without Agent-Directed Optimization}
\label{sec:supp-no-agent-optimization}
We start from the same pose-prior fits as the full method and optimize each keyframe once with the default settings. We disable the quality gate, the director's settings search, and keyframe redrafting.
To regenerate the video, we use the new draft keyframe renderings with the same text prompt, random seed, keyframe selection, and camera as in the full method.
We also use the default settings for video keyframes and keep all other steps fixed.
This leaves contorted poses that would fail the gate. For example, when the person climbs onto the bed, the legs fold under the body and pass through the guard rail (Fig.~\ref{fig:supp-ablation-bunk}, w/o agentic opt).

\subsection{Without the Video Prior}
\label{sec:supp-no-video}
We omit video generation and motion recovery, then fit the motion draft to the optimized draft keyframes using the full method's motion fitting and full-sequence refinement.
The resulting motion inherits the unnatural poses and stiff transitions of the procedural draft (Fig.~\ref{fig:supp-ablation-bunk}, w/o video).

\section{Agent Budget and LLM Choice}
\label{sec:supp-agent-budget-llm}

\subsection{Extended-Budget Agentic Comparison}
\label{sec:supp-extended-budget}
\input{figures/supp_extended_budget_revised}
To evaluate how well a frontier LLM can generate motion on its own, we give the Agent-Only baseline more time to refine its output.
In the main comparison, the Agent-Only baseline uses Opus 5.5 with a 30-minute budget and at most one revision. To assess the effect of this budget, we rerun the bathtub case with three hours of wall-clock time and unlimited revisions. The prompt asks the agent to produce the best motion it can under explicit quality criteria. We provide the same tools for numerical scene inspection, native SMPL-X posing, optional analytical inverse kinematics, and rendering.
After 84 minutes, 9 submitted motions, and 76 tool calls, the agent stops on its own because it expects little improvement from further revisions. As shown in Fig.~\ref{fig:supp-extended-budget} (1st row), the final motion completes the action but still exhibits unnatural poses and stiff transitions.

\subsection{Weaker LLM Agents}
\label{sec:supp-weaker-llm}
To assess the robustness of \OURS to LLM choice, we test whether it still produces plausible interactions with a weaker model.
We evaluate Claude Sonnet 5.5 in place of Opus 5.5 for planning, drafting, review, and optimization direction. We rerun the full video pipeline on six cases with the same budget (Table~\ref{tab:supp-llm}). The motions show more penetration with Sonnet 5.5, though the interactions remain plausible.
Fig.~\ref{fig:supp-extended-budget} (2nd and 3rd rows) shows the motions from both models for the bathtub case.

\input{tables/supp_llm_revised}

%% file: figures/supp_shelf_hypotheses.tex
\centering
\includegraphics[width=\textwidth]{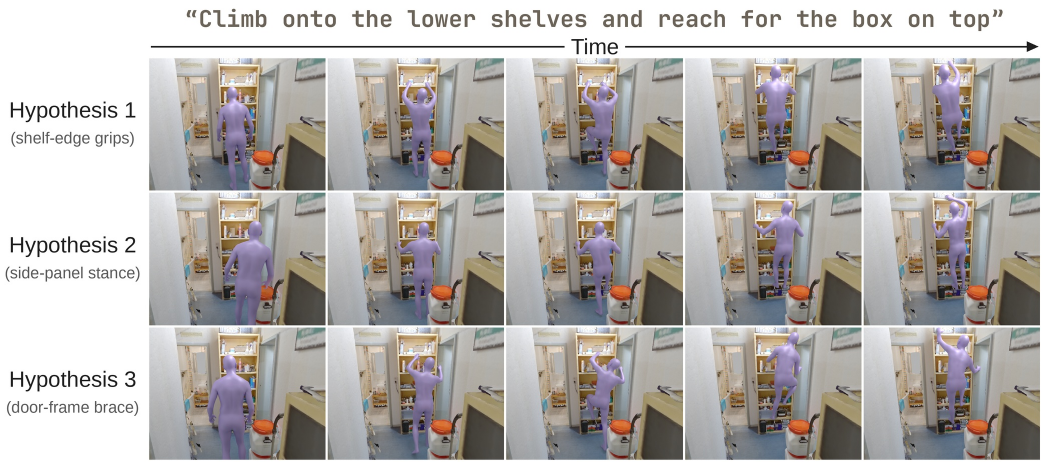}
\caption{\textbf{Multiple contact-plan hypotheses.} For prompt ``climb onto the lower shelves and reach for the box on top'', \OURS plans three hypotheses with different contact strategies: gripping the shelf edges (top), standing on the side panels (middle), and bracing against the door frame (bottom). Each hypothesis is drafted, grounded and refined into a complete motion.}
\label{fig:supp-shelf-hypotheses}

%% file: figures/supp_qualitative_comparison_revised.tex
\begin{figure*}[!tp]
    \centering
    \includegraphics[width=\textwidth,height=0.95\textheight,keepaspectratio]{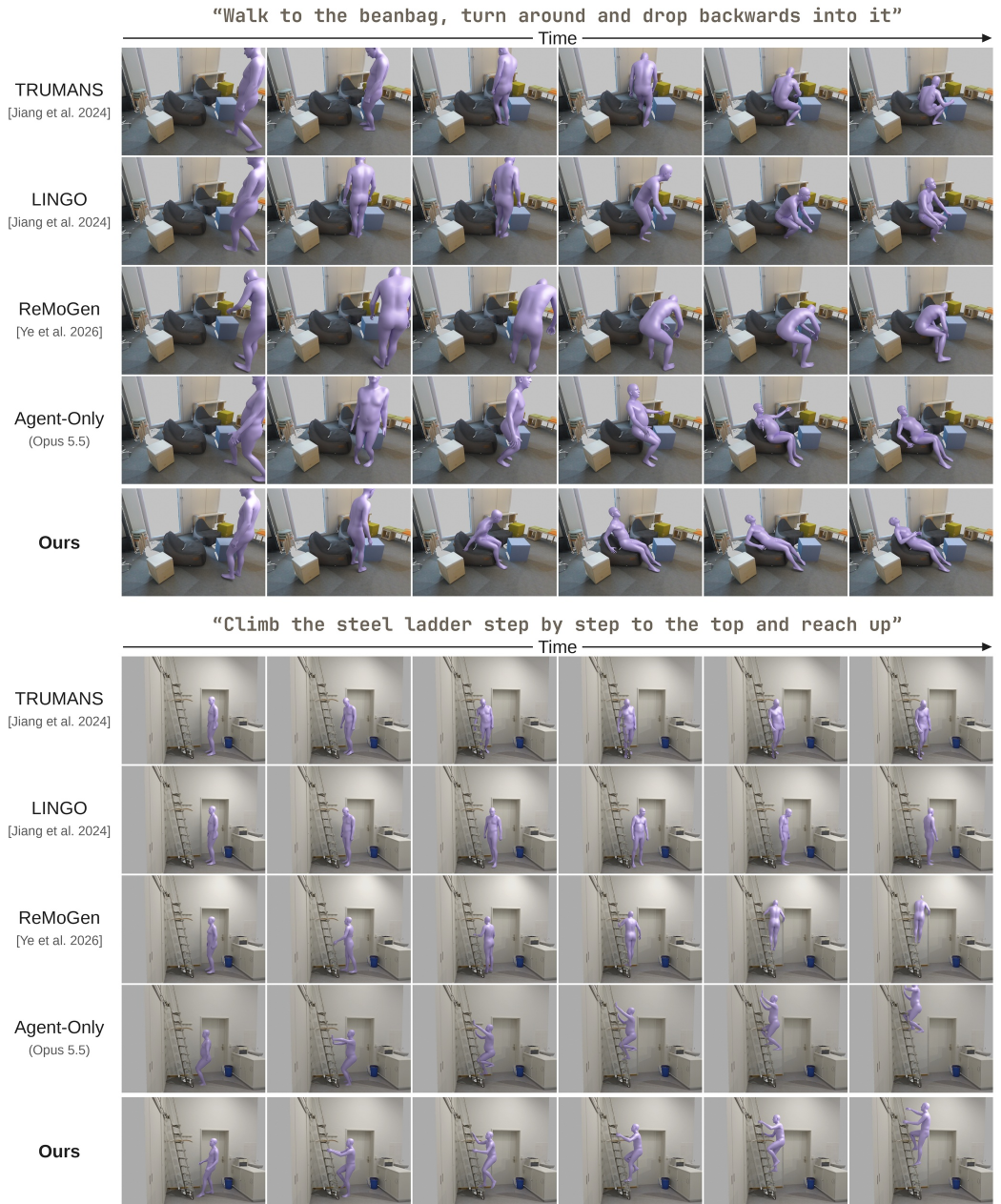}
    \caption{\textbf{Additional qualitative comparison.} We compare TRUMANS~\cite{jiang2024scaling}, LINGO~\cite{jiang2024autonomous}, ReMoGen~\cite{ye2026remogen}, an Agent-Only baseline using Opus 5.5, and CoAct (Ours). 
    Our method produces a more natural reclining pose in the beanbag (top), and coordinates better hand and foot contacts on successive ladder rungs (bottom).
    }
    \label{fig:supp-qualitative-comparison}
\end{figure*}

%% file: figures/supp_synthetic_comparison.tex
\begin{figure*}[!tp]
    \centering
    \includegraphics[width=\textwidth,height=\textheight,keepaspectratio]{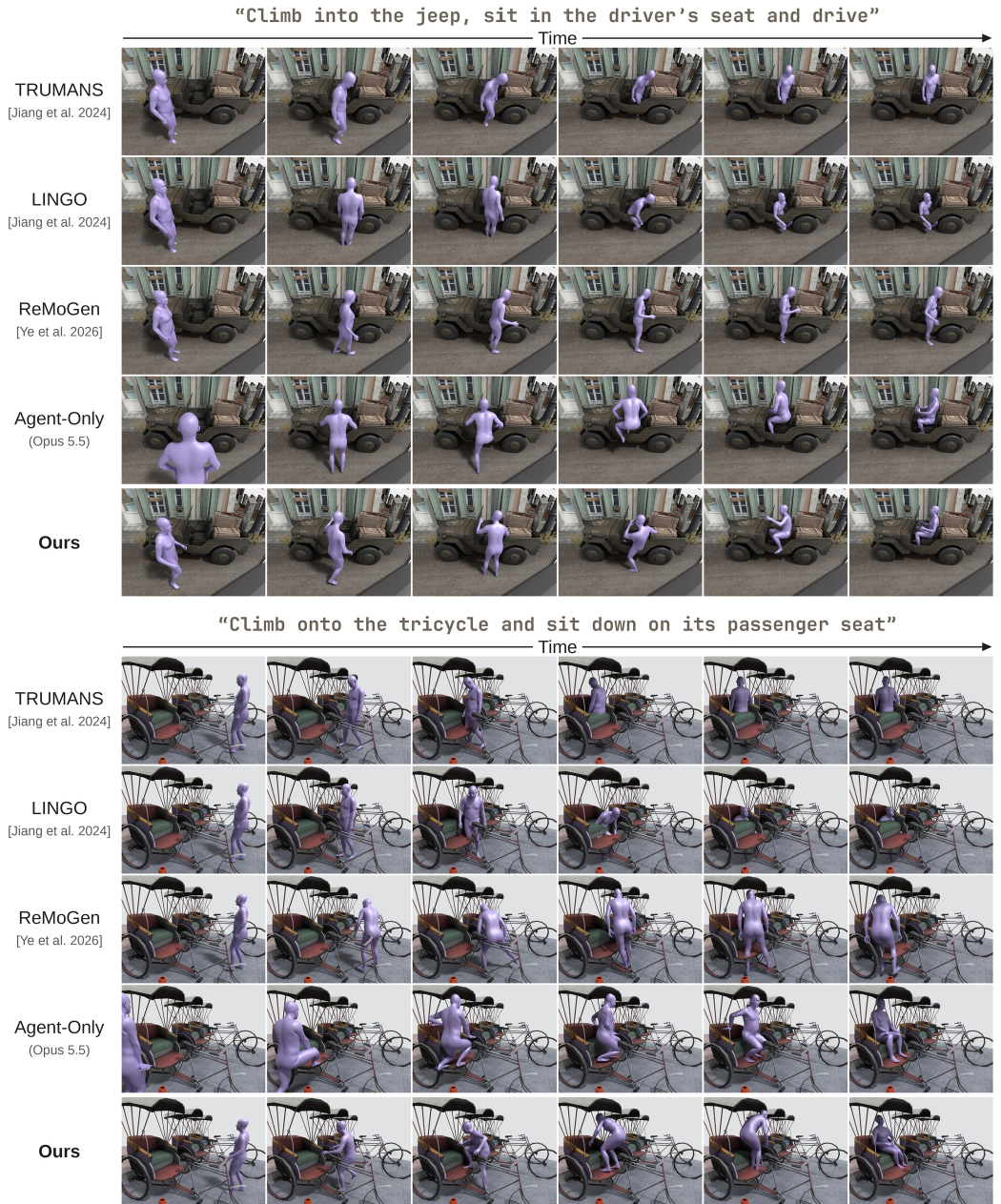}
    \caption{\textbf{Qualitative comparison in synthetic scenes.} We compare TRUMANS~\cite{jiang2024scaling}, LINGO~\cite{jiang2024autonomous}, ReMoGen~\cite{ye2026remogen}, an Agent-Only baseline using Opus 5.5, and CoAct (Ours) in two textured synthetic scenes. Our method adapts hand and foot placement to the geometry of each vehicle, producing a more natural transition from climbing to sitting.}
    \label{fig:supp-synthetic-comparison}
\end{figure*}

%% file: tables/synthetic_revised.tex
\begin{table*}[t]
\centering
\renewcommand{\arraystretch}{0.96}
\setlength{\aboverulesep}{1.5pt}
\setlength{\belowrulesep}{2pt}
\caption{\textbf{Comparison to baselines on synthetic scenes.} We average results over 5 synthetic interaction cases using the metrics in Table~\ref{tab:main}. 
Our method scores best on naturalness and VLM-rated text alignment, while baselines can reduce scene penetration by using distorted poses or failing to reach the interaction target.
}
\label{tab:synthetic}
\setlength{\tabcolsep}{3.2pt}
\resizebox{0.8\textwidth}{!}{%
\begin{tabular}{l cc cc ccccc}
\toprule
& \multicolumn{2}{c}{Naturalness} & \multicolumn{2}{c}{Semantics} & \multicolumn{5}{c}{Penetration} \\
\cmidrule(lr){2-3}\cmidrule(lr){4-5}\cmidrule(lr){6-10}
& VPoser $\|z\|^2\downarrow$ & VLM$\uparrow$ & TA$\uparrow$ & VLM$\uparrow$ & \multicolumn{2}{c}{Mean (cm)$\downarrow$} & \multicolumn{2}{c}{Frames $>$2\,cm (\%)$\downarrow$} & Self (\%)$\downarrow$ \\
& & & & & none & 1\,cm & none & 1\,cm & \\
\midrule
TRUMANS~\cite{jiang2024scaling} & 19.9 & 51.6 & -0.38 & 43.8 & 6.77 & 6.28 & 69.6 & 64.5 & 1.48 \\
LINGO~\cite{jiang2024autonomous} & 17.7 & 51.8 & -0.51 & 35.8 & 5.28 & 4.76 & 63.0 & 42.0 & 1.45 \\
ReMoGen~\cite{ye2026remogen} & 17.2 & 47.0 & -0.72 & 45.8 & 4.17 & 3.95 & 48.5 & 46.6 & 0.44 \\
Agent-Only (Opus 5.5) & 41.2 & 58.0 & \textbf{0.09} & 84.2 & \textbf{2.09} & \textbf{1.58} & \textbf{44.7} & \textbf{36.3} & 2.14 \\
\midrule
\OURS (Ours) & \textbf{11.9} & \textbf{62.2} & -0.03 & \textbf{87.4} & 2.80 & 2.17 & 63.4 & 47.3 & \textbf{0.03} \\
\bottomrule
\end{tabular}}
\end{table*}

%% file: figures/supp_ablation_bunk_revised.tex
\begin{figure*}[!tp]
    \centering
    \includegraphics[width=\textwidth]{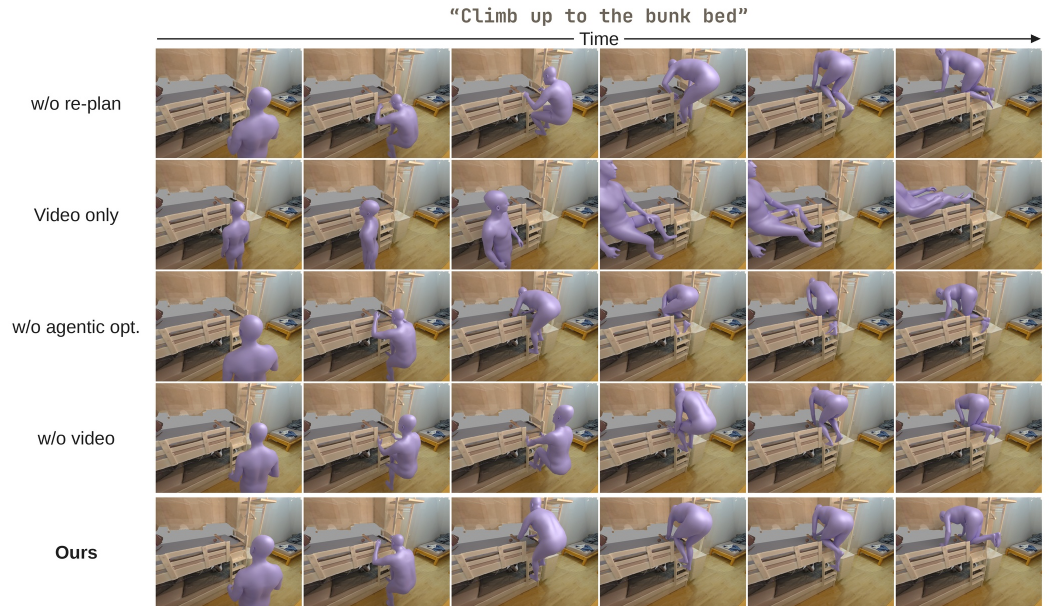}
    \caption{\textbf{Visual comparison of the ablations.} For prompt ``climb up to the bunk bed'', all rows use the same camera. From top to bottom, we show the variants without contact re-planning, without 3D grounding, without agent-directed optimization, and without the video prior, followed by the full \OURS.
    Our full method produces a smooth climb from the ladder onto the bunk, while the ablations show skipped steps, floating feet, or distorted poses.
    }
    \label{fig:supp-ablation-bunk}
\end{figure*}

%% file: figures/supp_extended_budget_revised.tex
\begin{figure*}[!tp]
    \centering
    \includegraphics[width=\textwidth]{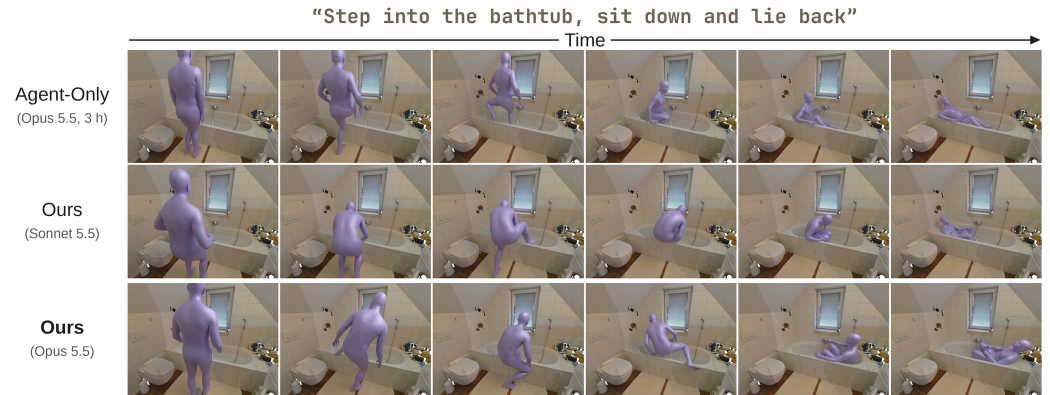}
    \caption{\textbf{Extended agent budget and a weaker LLM.} We render all versions of ``Step into the bathtub, sit down and lie back'' from the same camera. The top row shows Agent-Only with Opus 5.5 and a three-hour budget. The middle and bottom rows show \OURS with Claude Sonnet 5.5 and Opus 5.5, respectively, for all agent stages. With either LLM, \OURS produces a smoother transition from stepping into the tub to lying back than Agent-Only does with its extended budget.}
    \label{fig:supp-extended-budget}
\end{figure*}

%% file: tables/supp_llm_revised.tex
\begin{table}[t]
\centering
\caption{\textbf{Weaker LLM agents.} We run the full pipeline on 6 cases, replacing Opus 5.5 with Claude Sonnet 5.5 at every agent stage. We use the metrics in Table~\ref{tab:ablation}.}
\label{tab:supp-llm}
\setlength{\tabcolsep}{2.5pt}
\resizebox{\columnwidth}{!}{%
\begin{tabular}{l cc cc ccccc}
\toprule
& \multicolumn{2}{c}{Naturalness} & \multicolumn{2}{c}{Semantics} & \multicolumn{5}{c}{Penetration} \\
\cmidrule(lr){2-3}\cmidrule(lr){4-5}\cmidrule(lr){6-10}
& VPoser & VLM & TA & VLM & \multicolumn{2}{c}{Mean (cm)$\downarrow$} & \multicolumn{2}{c}{$>$2\,cm (\%)$\downarrow$} & Self \\
& $\|z\|^2\downarrow$ & $\uparrow$ & $\uparrow$ & $\uparrow$ & none & 1\,cm & none & 1\,cm & (\%)$\downarrow$ \\
\midrule
\OURS (Sonnet 5.5) & 16.8 & 59.0 & \textbf{-0.51} & 83.3 & 3.37 & 2.66 & 74.7 & 61.6 & 0.79 \\
\midrule
\OURS (Opus 5.5) & \textbf{14.1} & \textbf{66.8} & -0.55 & \textbf{86.8} & \textbf{2.96} & \textbf{2.27} & \textbf{69.0} & \textbf{53.1} & \textbf{0.12} \\
\bottomrule
\end{tabular}}
\end{table}